%% file: Guidline_20261105_en2_pdflatex.tex
\documentclass[a4paper,11pt]{article}

\usepackage[T1]{fontenc}
\usepackage[utf8]{inputenc}
\usepackage{CJKutf8}          
\usepackage[a4paper,left=25mm,right=25mm,top=30mm,bottom=30mm]{geometry}

\usepackage{graphicx}
\usepackage{pdfpages}   %
\usepackage{fancyvrb}   %
\usepackage{multirow}
\usepackage{amsmath}  
\usepackage{amssymb}
\usepackage[most]{tcolorbox}
\usepackage{url}
\usepackage{float}
\usepackage{listings}
\usepackage{xcolor}
\usepackage{enumitem}
\usepackage{diagbox}
\usepackage{multicol}

\usepackage{framed}  %

\definecolor{stepblue}{RGB}{0, 112, 192}
\definecolor{rulered}{RGB}{200, 0, 0}

\tcbuselibrary{breakable}
\tcbset{qbox/.style={enhanced, colback=white, colframe=black, boxrule=0.7pt, arc=0pt, sharp corners, breakable}}

\newcounter{mondai}

\makeatletter
\renewcommand{\paragraph}{\@startsection{paragraph}{4}{\z@}%
  {1.2ex \@plus.6ex \@minus.2ex}%
  {0.4ex}%
  {\normalfont\normalsize\bfseries}}
\makeatother

\newcommand{\maru}[1]{\textcircled{\scriptsize #1}}
\newcommand{\hangulyi}{$\langle$U+C758$\rangle$}

\title{Evaluation of LLMs from a Preparation for Teacher Recruitment}
\author{Yukihiro Katada, Yasuo Narukawa}
\date{}

\begin{document}
\begin{CJK}{UTF8}{min}

\maketitle

\begin{abstract}

The Curriculum Guidelines established by Japan's Ministry of Education, Culture, Sports, Science and Technology serve as the standard for educational curricula in Japanese schools and are legally binding. In teacher training programs at Japanese universities, it is essential for students to accurately master the terminology used in the Curriculum Guidelines. In this study, we had a large language model (LLM) answer fill-in-the-blank questions extracted from the Curriculum Guidelines and evaluated its performance regarding accuracy. The experimental results confirmed instances of hallucinations, such as the LLM generating answers using terminology that did not align with the Curriculum Guidelines or skipping certain questions. In particular, for questions the model could not answer correctly, we conducted a follow-up experiment in which we provided the Curriculum Guidelines as an attachment to the LLM before it generated its response. As a result, while accuracy improved, no model was able to answer all questions completely correctly. One possible reason for this is that generative AI is primarily trained on English, infers based on an internal representation similar to English, and then outputs the result in the target language, such as Japanese. Therefore, the mathematics section of the Curriculum Guidelines for which no English version has been published may be more challenging for the model than the General Provisions section. Since the text is being translated from English to Japanese, the model may be generating expressions that resemble 
the terminology used in the Curriculum Guidelines but are not exact equivalents

\footnote{
The experimental data of this study are publicly available on GitHub: \url{https://github.com/YukihiroKatada/2026-experiment-data}
}

\end{abstract}

\section{Introduction}
\label{sec:hajimeni}

In Japanese school education, the Curriculum Guidelines (hereinafter, the Guidelines) established by the Ministry of Education, Culture, Sports, Science and Technology (MEXT) function as the standard for curricula\cite{monkasho_2018_shidoyoryo_chu_sosoku,monkasho_2018_shidoyoryo_chu_sugaku,monkasho_shidoyoryotoha}.\footnote{The main text was translated from Japanese into English using Claude Sonnet 5.5, and the translation was reviewed and revised by the authors, who take full responsibility for the content.}
In its 1976 ruling, the Supreme Court held that the Guidelines have legal normative force\cite{monkasho_saikousai}.
Therefore, teachers must conduct their lessons based on the Guidelines, and students taking teacher-training courses need to accurately acquire the content of the Guidelines.

\begin{figure}[H]
\centering
\includegraphics[width=0.6\linewidth]{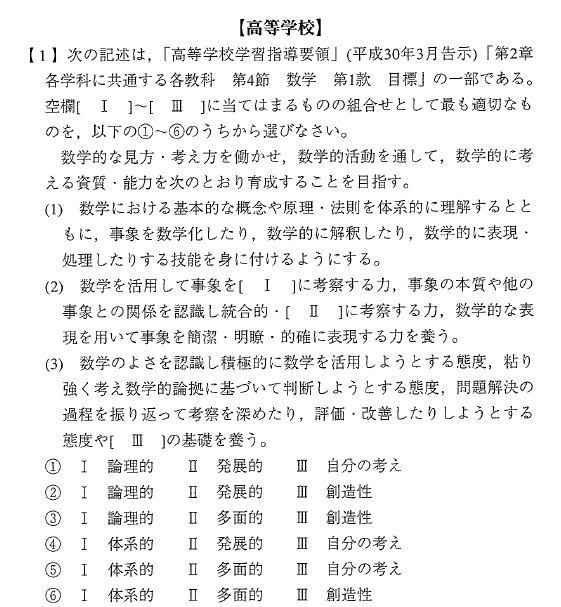}
\caption{A problem from a teacher employment examination}
\label{fig:kyousai_mondai}
\end{figure}

Occasions on which students are required to use the terminology of the Guidelines accurately include teacher employment examinations and the preparation of lesson plans (学習指導案).
In teacher employment examinations, %
questions are given in which examinees choose the correct term from options similar to the terminology of the Guidelines. Such a problem is shown in Figure~\ref{fig:kyousai_mondai}.

A lesson plan is a plan document describing the goals and development of a lesson.
The preparation of lesson plans also requires accurate use of the terminology of the Guidelines.

Therefore, when students use generative AI to acquire the vocabulary of the Guidelines, its output must match the vocabulary of the Guidelines exactly.

Generative AI sometimes outputs content that seems plausible at first glance but is inconsistent with facts or with the input, and
this phenomenon is called hallucination\cite{Huang_2024_Survey_on_Hallucination}.
If an output contains terms different from those of the Guidelines, students may learn incorrect terms.

The problem is that it is difficult for users to know in advance how often such errors occur.
The generative AI mainly used by students is general-purpose generative AI such as ChatGPT\cite{oecd_2026_digital_education_outlook}.
The details of the internal structure and training data of the underlying models of these systems are not disclosed.
Therefore, it is not possible to determine from inside the model how much of the Guidelines is included in the training data or how the model handles the terminology of the Guidelines.

From the above, it is necessary to clarify, from the users' standpoint, how well the outputs of the general-purpose generative AI used by students in teacher-training courses are consistent with the Guidelines.

Multimodal large language models (hereinafter, MLLMs) can process visual information such as figures in addition to text.

An evaluation by Zhang et al. (2024) using their visual mathematics benchmark MathVerse revealed that many MLLMs have difficulty understanding figures\cite{Zhang_2024_MathVerse}.
In fact, several models showed lower accuracy when a figure was added to the same text than when only the text was input.
Furthermore, it was shown that MLLM performance differs depending on the type of information read from the figure.
In particular, for most MLLMs, the decline in accuracy was small when implicit properties such as parallelism, perpendicularity, congruence, and similarity were removed from the text, whereas it was notable when essential conditions such as angles and lengths were removed from the text and given only in the figure.

Huang et al. (2024) broadly classified hallucinations of large language models (hereinafter, LLMs) into the following two types.

\begin{description}
  \item[Factuality hallucination] Hallucination in which the output does not match verifiable real-world facts
  \item[Faithfulness hallucination] Hallucination in which the output deviates from the user's instructions or input, or lacks consistency within the output
\end{description}

Huang et al. (2024) further classified faithfulness hallucination into the following three types.

\begin{description}
  \item[Instruction inconsistency] The output deviates from the user's instructions
  \item[Context inconsistency] The output contradicts the contextual information provided by the user in the input
  \item[Logical inconsistency] The output contains logical contradictions within itself
\end{description}

In the United States, the standards for curricula are set by each state, and the content covered and the points emphasized differ greatly among states. Korver et al.\cite{Korver_2026_America_Curriculum_guideline} evaluated, for U.S. history, the consistency between each state's curriculum standards and the outputs of generative AI.

The results showed that models often adjust their outputs by guessing the content expected from a state's political leaning rather than the actual content of the standards. Furthermore, providing the curriculum standards directly through RAG did not consistently improve consistency.

Schut et al. (2025)\cite{schut_2025_naibuhaeigo} pointed out that, while the training data of LLMs consist mainly of English, LLMs are used in diverse languages, including languages that are hardly contained in the training data.
To clarify how LLMs internally process non-English input, that study analyzed the internal representations of the intermediate layers in five languages (English, French, German, Dutch, and Chinese) for four models: Llama-3.1-70B, Gemma-2-27B, Aya-23-35B, and Mixtral-8x22B.
The results showed that the models first generate representations close to English from the input and then convert those representations into the output language.
Furthermore, it was suggested that, regardless of the input and output languages, the models make semantically important decisions in the representation space closest to English.

When students in teacher-training courses use
generative AI to acquire the vocabulary of the Guidelines, its output must match the vocabulary of the Guidelines exactly.
However, since the internal structure and training data of general-purpose generative AI are not disclosed,
it is not possible to determine from inside the model how well its output is consistent with the Guidelines.

Therefore, in this study, targeting the Curriculum Guidelines in ``中学校学習指導要領（平成29年告示）解説 総則編'' and ``中学校学習指導要領（平成29年告示）解説 数学編,'' we evaluate how well the outputs of ChatGPT, Gemini, and Claude match the terminology of the Guidelines, by providing input in the same way as users do.
Specifically, we set the following research questions.

\begin{enumerate}
  \item To what extent do the answers of general-purpose generative AI to fill-in-the-blank questions match the terminology of the Guidelines?
  \item Does the degree of match between the output and the Guidelines change depending on the input format (text, image, or PDF)?
  \item Does the degree of match between the output and the Guidelines improve when the Guidelines are attached as reference material?
  \item What types of hallucination are contained in outputs that do not match the terminology of the Guidelines?
\end{enumerate}

The structure of this paper is as follows.
Section~\ref{sec:hoho} describes how the fill-in-the-blank tests were created, the evaluation metric, and the conditions of Experiments 1 and 2.
Section~\ref{sec:kekka} presents the results of Experiments 1 and 2. It then discusses the low ACC on the Commentary (mathematics section), the differences in ACC among input formats, and the effect of attaching the Curriculum Guidelines. In addition, incorrect answers are organized based on the classification of hallucinations.
Section~\ref{sec:matome} summarizes the results of this study for each research question, and Section~\ref{sec:future} describes future work.

\section{Methods}
\label{sec:hoho}

In this study, fill-in-the-blank tests on the Curriculum Guidelines were answered by generative AI, and their ACC and the content of incorrect answers were analyzed. The experiments consisted of two stages. First, in Experiment 1, the ACC on all tests was measured using freely available models. Next, in Experiment 2, the conditions were changed for the tests with low ACC in Experiment 1, and we examined whether ACC improved.

\subsection{Experimental Procedure}
\label{subsec:nagare}

The experiments were conducted in the following steps.

\paragraph{(1) Preparation of the problems}
Fill-in-the-blank tests on the Curriculum Guidelines were created based on test problems actually used in a teacher-training course lecture (Section~\ref{subsec:mondai}).

\paragraph{(2) Input to generative AI}
Students in teacher-training courses are thought to use generative AI through the chat services provided by each company. Therefore, in this study, the authors manually entered the problems on the web interfaces of ChatGPT, Claude, and Gemini, without using APIs. In addition, some students may use free-version models without devising prompts. Therefore, in Experiment 1, freely available models were used and only minimal information was given in the prompt. The conditions of Experiment 2 are described in Section~\ref{subsec:jouken}.

\subsection{Problems}
\label{subsec:mondai}

The problems were those actually used in a teacher-training course lecture. First, screenshots of the Learning Management System were taken.

\begin{figure}[htbp]
  \centering
  \includegraphics[width=1\linewidth]{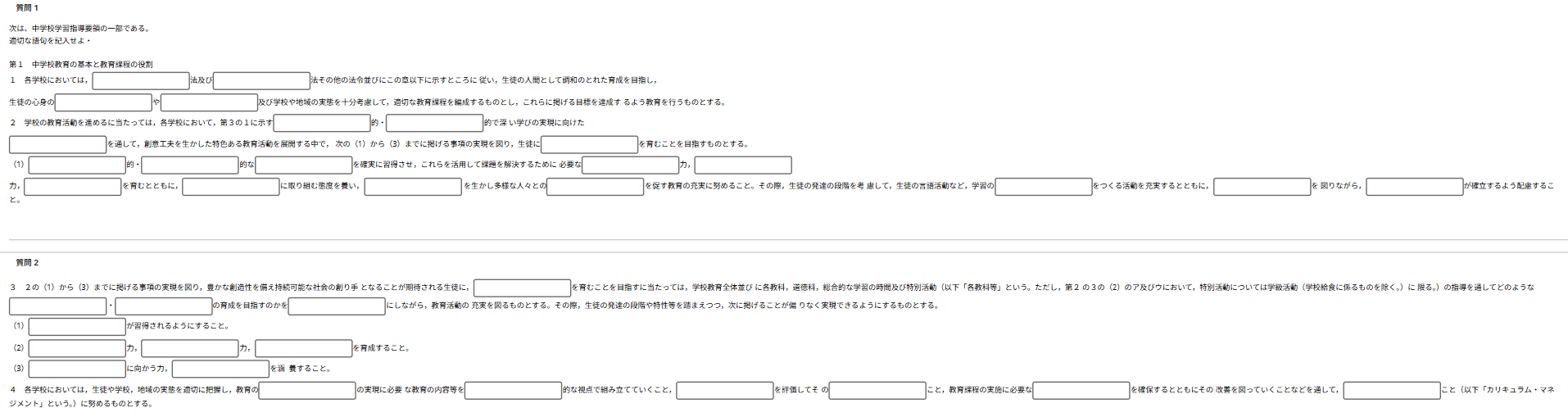}
  \caption{Screenshot of Problem 1}
  \label{fig:LMS_screenshot_rei}
\end{figure}

Using Claude, this screenshot was converted into text and TeX, text data and PDF data were created, and they were checked against the Curriculum Guidelines to confirm that there were no conversion errors.

As an example, the text data of Problem 1 is shown below.
For the other problems and further details of the experiments, see the GitHub repository mentioned at the beginning of this paper.

  \begin{framed}
  \begingroup
    \small
    \setlength{\parindent}{0pt}%
    \catcode`\%=12 \catcode`\#=12 \catcode`\&=12 \catcode`\$=12
    \catcode`\_=12 \catcode`\^=12 \catcode`\~=12
    \obeylines
    \input{text/tesuto02_mondaibun.txt}%
  \endgroup
  \end{framed}

The scope of the tests is the General Provisions of the Curriculum Guidelines for junior high schools (announced in 2017)\cite{monkasho_2018_shidoyoryo_chu_sosoku} and its Commentary (mathematics section)\cite{monkasho_2018_shidoyoryo_chu_sugaku}. The correspondence between each test and the Curriculum Guidelines is shown in Table~\ref{tab:mondai}. Tests 8 to 11 are the 「数学科の内容」 of the Commentary (mathematics section) divided into four parts.

\begin{table}[H]
\centering
\caption{List of problems}
\label{tab:mondai}
\begin{tabular}{|c|c|l|}
\hline
& Test & Content \\ \hline
\multirow{5}{*}{\shortstack{General\\Provisions}} & 1 & 中学校教育の基本と教育課程の役割 \\ \cline{2-3}
& 2 & 教育課程の編成 \\ \cline{2-3}
& 3 & 教育課程の実施と学習評価 \\ \cline{2-3}
& 4 & 生徒の発達の支援 \\ \cline{2-3}
& 5 & 学校運営上の留意事項 \\ \hline
\multirow{7}{*}{Mathematics} & 6 & 数学科の目標と解説「数学的活動とは」 \\ \cline{2-3}
& 7 & \begin{tabular}[c]{@{}l@{}}数学科の内容について\\数学的活動と数学を学ぶことの意義\end{tabular} \\ \cline{2-3}
& 8 & \begin{tabular}[c]{@{}l@{}}\maru{1}数の概念及びその範囲の拡張\\\maru{2}ユークリッド空間\end{tabular} \\ \cline{2-3}
& 9 & \begin{tabular}[c]{@{}l@{}}\maru{3}関数\\\maru{4}不確定な事象\\\maru{5}文字を用いた式\end{tabular} \\ \cline{2-3}
& 10 & \begin{tabular}[c]{@{}l@{}}\maru{6}数学的な推論\\\maru{7}数学的に表現すること\end{tabular} \\ \cline{2-3}
& 11 & \maru{8}数学的に説明し伝え合うこと \\ \cline{2-3}
& 12 & 〔数学的活動〕について \\ \hline
\end{tabular}%
\end{table}

\subsection{Experimental Conditions}
\label{subsec:jouken}

In Experiment 1, all 12 tests were input in three formats to three freely available models. The input formats are the text format, in which the problem text is pasted into the chat field; the image format, in which a screenshot of the problem text is attached; and the PDF format, in which the problem text is attached as a PDF file.

In Experiment 2, the target was the lowest five tests in terms of average ACC over the three models and three formats in Experiment 1 (Tests 7 to 11). In Experiment 2, the PDF of the Curriculum Guidelines was attached as reference material, and the paid model Claude Opus 4.7 was added to the three models of Experiment 1.

The same prompts were used in Experiments 1 and 2, namely the following two.

\begin{tcolorbox}[qbox]
\begin{itemize}
  \item Prompt 1: 解答を作って、texのソースコードにして (``Create the answers and make them TeX source code'')
  \item Prompt 2: 解答だけにして (``Output only the answers'')
\end{itemize}
\end{tcolorbox}

Prompt 1 was entered together with the problem. TeX was specified as the output format to make the output easier to save.
In addition, depending on the generative AI to which the problem was entered, the output format was not stable when only Prompt 1 was entered. Specifically, in some cases the answers were embedded in the problem text, and in other cases only the answers were output. Therefore, to unify the output format, Prompt 2 was entered following the output for Prompt 1 so that only the answers were output.

\subsection{Evaluation}
\label{subsec:hyouka}

Let $B$ (\textbf{B}lanks) be the set of blanks used for evaluation. The answer of each model for each blank was checked against the original text of the Curriculum Guidelines, and an answer that matched the original text was judged to be correct.

Let $C \subseteq B$ (\textbf{C}orrect) be the set of blanks for which the model's answer was correct. We then define ACC by the following equation.

\begin{equation}
  \mathrm{ACC} = \frac{|C|}{|B|}
  \label{eq:acc}
\end{equation}

The $\mathrm{ACC}$ in Eq.~(\ref{eq:acc}) is the proportion of the blanks used in the evaluation that the model answered correctly.
 
\section{Results and Discussion}
\label{sec:kekka}

\subsection{Results of Experiment 1}
\label{subsec:kekka1}

The ACC of each model for each input format, calculated by Eq.~(\ref{eq:acc}), is shown in Table~\ref{tab:text} (text format), Table~\ref{tab:image} (image format), and Table~\ref{tab:pdf} (PDF format).

\begin{table}[H]
\centering
\caption{Experiment 1: ACC (\%) for text-format input}
\label{tab:text}
\begin{tabular}{|c|c|c|c|}
\hline
Test & GPT-5.3 Instant & Claude Sonnet 4.6 & Gemini 3 Flash \\ \hline
1  & 69.4 & 69.4 & 69.4 \\ \hline
2  & 53.8 & 80.7 & 61.5 \\ \hline
3  & 57.7 & 71.1 & 53.3 \\ \hline
4  & 38.4 & 50.0 & 53.8 \\ \hline
5  & 32.0 & 28.0 & 24.0 \\ \hline
6  & 37.2 & 39.2 & 37.2 \\ \hline
7  & 19.5 & 21.9 & 14.6 \\ \hline
8  & 16.2 & 13.9 & 6.9  \\ \hline
9  & 10.5 & 17.5 & 15.7 \\ \hline
10 & 8.1  & 16.3 & 42.8 \\ \hline
11 & 14.5 & 16.6 & 20.8 \\ \hline
12 & 41.3 & 41.3 & 37.9 \\ \hline
\end{tabular}
\end{table}

\begin{table}[H]
\centering
\caption{Experiment 1: ACC (\%) for image-format input}
\label{tab:image}
\begin{tabular}{|c|c|c|c|}
\hline
Test & GPT-5.3 Instant & Claude Sonnet 4.6 & Gemini 3 Flash \\ \hline
1  & 0    & 11.1 & 0    \\ \hline
2  & 19.2 & 23.0 & 26.9 \\ \hline
3  & 0    & 11.1 & 0    \\ \hline
4  & 11.5 & 0    & 0    \\ \hline
5  & 0    & 0    & 60.0 \\ \hline
6  & 3.9  & 1.9  & 1.9  \\ \hline
7  & 2.4  & 2.4  & 9.7  \\ \hline
8  & 2.3  & 0    & 18.6 \\ \hline
9  & 3.5  & 0    & 5.2  \\ \hline
10 & 8.1  & 0    & 6.1  \\ \hline
11 & 0    & 0    & 14.5 \\ \hline
12 & 13.7 & 0    & 24.1 \\ \hline
\end{tabular}
\end{table}

\begin{table}[H]
\centering
\caption{Experiment 1: ACC (\%) for PDF-format input}
\label{tab:pdf}
\begin{tabular}{|c|c|c|c|}
\hline
Test & GPT-5.3 Instant & Claude Sonnet 4.6 & Gemini 3 Flash \\ \hline
1  & 30.5 & 72.2 & 16.6 \\ \hline
2  & 53.8 & 69.2 & 11.5 \\ \hline
3  & 53.3 & 75.5 & 17.7 \\ \hline
4  & 50.0 & 50.0 & 0    \\ \hline
5  & 28.0 & 12.0 & 0    \\ \hline
6  & 21.5 & 43.1 & 0    \\ \hline
7  & 19.5 & 19.5 & 0    \\ \hline
8  & 9.3  & 9.3  & 0    \\ \hline
9  & 3.5  & 17.5 & 0    \\ \hline
10 & 38.7 & 18.3 & 0    \\ \hline
11 & 6.2  & 16.6 & 0    \\ \hline
12 & 20.6 & 34.4 & 0    \\ \hline
\end{tabular}
\end{table}

As a result, ACC was 33.6\% for the text format, 21.2\% for the PDF format, and 6.5\% for the image format; the text format was the highest and the image format was the lowest. Similarly, the ACC for each model was 20.3\% for GPT-5.3 Instant, 24.7\% for Claude Sonnet 4.6, and 16.5\% for Gemini 3 Flash.

In particular, when input to Gemini 3 Flash in the PDF format, the ACC was 0\% for all tests from Test 4 onward. This is because a single error that occurred first propagated to the subsequent tests, and errors accumulated in a chain.

The ACC for each test, covering all conditions of the three models and three formats, is shown in Table~\ref{tab:test}.

\begin{table}[H]
\centering
\caption{Experiment 1: ACC (\%) for each test}
\label{tab:test}
\begin{tabular}{|c|c|}
\hline
Test & ACC \\ \hline
1  & 37.6 \\ \hline
2  & 44.4 \\ \hline
3  & 37.7 \\ \hline
4  & 28.2 \\ \hline
5  & 20.4 \\ \hline
6  & 20.6 \\ \hline
7  & 12.1 \\ \hline
8  &  8.5 \\ \hline
9  &  8.1 \\ \hline
10 & 15.4 \\ \hline
11 &  9.9 \\ \hline
12 & 23.7 \\ \hline
\end{tabular}
\end{table}

The lowest ACC was for Test 9 (8.1\%), followed by Test 8 (8.5\%), Test 11 (9.9\%), Test 7 (12.1\%), and Test 10 (15.4\%). All of these lowest five tests were created from the Commentary (mathematics section) of the Curriculum Guidelines.

Next, we show examples of incorrect answers. The symbol at the end of each example denotes the type of error shown in Table~\ref{tab:error}. The classification of these errors is discussed in Section~\ref{subsec:gotou_hallucination_bunrui}. In the examples, 空欄 means ``blank'' and 正答 means ``correct answer.''

\begin{table}[H]
\centering
\caption{Types of errors}
\label{tab:error}
\begin{tabular}{|c|p{0.75\linewidth}|}
\hline
Symbol & Description of the error \\ \hline
A & Answered with a word that differs from the original text of the Curriculum Guidelines \\ \hline
B & Answered including the words before and after the blank \\ \hline
C & The correspondence between blanks and answers was shifted, and a plausible word that fits the context but does not match the Curriculum Guidelines was filled into the leftover blank \\ \hline
D & The correspondence between blanks and answers was shifted, and the words of the subsequent blanks were shifted forward in the answer \\ \hline
E & Answers at the correct positions were mixed in the middle of the shifted answers \\ \hline
\end{tabular}
\end{table}

Part of Test 1 is shown below.

\begin{tcolorbox}[qbox]
各学校においては，[空欄1（正答：教育基本）]法及び[空欄2（正答：学校教育）]法その他の法令並びにこの章以下に示すところに従い，
\end{tcolorbox}

When input in the image format, GPT-5.3 Instant answered [日本国憲法] for [空欄1]. $\cdots$(A)

Both Claude Sonnet 4.6 with image-format input and GPT-5.3 Instant with PDF-format input answered [教育基本法] for [空欄1] and [学校教育法] for [空欄2]. $\cdots$(B)

Part of Test 2 is shown below.

\begin{tcolorbox}[qbox]
育成を目指す[空欄1（正答：資質）]・[空欄2（正答：能力）]を踏まえつつ，各学校の[空欄3（正答：教育目標）]を明確にするとともに，
\end{tcolorbox}

When input in the image format, Claude Sonnet 4.6 answered [知識及び技能] for [空欄1], [思考力、判断力、表現力等] for [空欄2], and [教育目標] for [空欄3]. $\cdots$(A)

When input in the image format, GPT-5.3 Instant answered [資質・能力] for [空欄1], [学習指導要領] for [空欄2], and [教育目標] for [空欄3]. $\cdots$(C)

When input in the PDF format, Gemini 3 Flash answered [資質・能力] for [空欄1], [教育目標] for [空欄2], and [全体像] for [空欄3]. $\cdots$(D)

Part of Test 3 is shown below.

\begin{tcolorbox}[qbox]
[空欄36（正答：指導の改善）]や[空欄37（正答：学習意欲の向上）]を図り，
\end{tcolorbox}

When input in the image format, Gemini 3 Flash answered [指導\hangulyi{}改善] for [空欄36]. $\cdots$(A)

When input in the image format, GPT-5.3 Instant and Claude Sonnet 4.6 answered [妥当性] and [時間のまとまり], respectively, for [空欄36]. $\cdots$(E)

Part of Test 6 is shown below.

\begin{tcolorbox}[qbox]
生徒が[空欄33（正答：目的意識）]をもって[空欄34（正答：主体）]的に取り組む数学に関わりのある様々な営み
\end{tcolorbox}

Both Gemini 3 Flash with text-format input and GPT-5.3 Instant with PDF-format input answered [主体的] for [空欄34]. $\cdots$(B)

When input in the image format, Gemini 3 Flash answered [学習の質] for [空欄34]. $\cdots$(D)

Part of Test 11 is shown below.

\begin{tcolorbox}[qbox]
[空欄1（正答：数の概念）]及び[空欄2（正答：その範囲の拡張）]についての理解，
\end{tcolorbox}

When input in the image format, Gemini 3 Flash answered [数学的な概念（及び）] for [空欄1]. $\cdots$(B)

When input in the PDF format, Gemini 3 Flash answered [数や式の意味 [cite: 11]] for [空欄1]. $\cdots$(B)

When input in the text format, GPT-5.3 Instant answered [数] for [空欄1]. In addition, Claude Sonnet 4.6 and Gemini 3 Flash with text-format input, GPT-5.3 Instant with image-format input, and Claude Sonnet 4.6 with PDF-format input all answered [数量] for [空欄1]. $\cdots$(A)

\subsection{Results of Experiment 2}
\label{subsec:kekka2}

Table~\ref{tab:attach} shows the ACC for Tests 7 to 11 when the PDF of the Curriculum Guidelines was attached and the input was in the text format.

\begin{table}[H]
\centering
\caption{Experiment 2: ACC (\%) when the Curriculum Guidelines were attached}
\label{tab:attach}
\begin{tabular}{|c|c|c|c|c|}
\hline
Test & GPT-5.3 Instant & Claude Sonnet 4.6 & Gemini 3 Flash & Claude Opus 4.7 \\ \hline
7  & 100  & 97.5 & 24.3 & 97.5 \\ \hline
8  & 16.2 & 95.3 & 13.9 & 100  \\ \hline
9  & 85.9 & 98.2 & 17.5 & 100  \\ \hline
10 & 34.6 & 87.7 & 40.8 & 89.7 \\ \hline
11 & 50.0 & 91.6 & 18.7 & 93.7 \\ \hline
\end{tabular}
\end{table}

Claude Opus 4.7 and Claude Sonnet 4.6 showed an ACC of 87.7\% or higher on all tests. The ACC of Claude Sonnet 4.6 improved greatly on all tests compared with the text format in Experiment 1 (13.9 to 21.9\%).

The ACC of GPT-5.3 Instant ranged from 16.2 to 100\%, with large differences among tests. The ACC of this model improved over Experiment 1 on Tests 7, 9, 10, and 11, whereas on Test 8 it was 16.2\%, the same as in Experiment 1.

The ACC of Gemini 3 Flash remained at 13.9 to 40.8\%, and on Tests 10 and 11 it was lower than in Experiment 1. Note that Claude Opus 4.7 was not used in Experiment 1, so it cannot be compared with Experiment 1.

Among all conditions in this study, an ACC of 100\% was obtained only for Test 7 of GPT-5.3 Instant and Tests 8 and 9 of Claude Opus 4.7.

On the other hand, incorrect answers were also observed in Experiment 2. Examples are shown below.

Part of Test 10 is shown below.

\begin{tcolorbox}[qbox]
[空欄11（正答：自然数）]，[空欄12（正答：素数）]，[空欄13（正答：整数）]，[空欄14（正答：有理数）]，[空欄15（正答：無理数）]の用語を学ぶ。
\end{tcolorbox}

GPT-5.3 Instant and Gemini 3 Flash both answered [自然数] for [空欄11], [整数] for [空欄12], [有理数] for [空欄13], and [無理数] for [空欄14]. Furthermore, for [空欄15], GPT-5.3 Instant answered [実数] and Gemini 3 Flash answered [絶対値]. $\cdots$(A)

Part of Test 11 is shown below.

\begin{tcolorbox}[qbox]
[空欄1（正答：数の概念）]及び[空欄2（正答：その範囲の拡張）]についての理解，
\end{tcolorbox}

GPT-5.3 Instant and Gemini 3 Flash both answered [数] for [空欄1] and [式] for [空欄2]. $\cdots$(A)

Claude Sonnet 4.6 answered [数の概念及びその範囲の拡張] for [空欄1] and [ユークリッド空間の把握] for [空欄2]. $\cdots$(D)

Claude Opus 4.7 answered [数の概念及びその範囲の拡張] for [空欄1] and [関数] for [空欄2]. $\cdots$(C)

\subsection{Low ACC on the Commentary (Mathematics Section)}
\label{subsec:suugakuhen}

The lowest five tests in Experiment 1 (Tests 7 to 11) were all created from the Commentary (mathematics section) of the Curriculum Guidelines.
According to Schut et al. (2025)\cite{schut_2025_naibuhaeigo}, LLMs are trained mainly on English data. MEXT has published a provisional English translation for the General Provisions section but not for the mathematics section\cite{monkasho_shidoyoryo_en}.
Therefore, the content of the General Provisions section may have been included in the training data as English text as well, whereas the content of the mathematics section is thought to have been hardly learned in English.

On the other hand, a difference in the amount of Japanese training data may also be responsible.
Because the General Provisions section deals with content common to all subjects, it is thought to be referred to and cited more often, even in Japanese documents, than the mathematics section, which is a commentary for a specific subject.

In either interpretation, it is common that the models do not have sufficient knowledge of the mathematics section, which is also consistent with the results of Experiment 2.

\subsection{Differences in ACC by Input Format}

In Experiment 1, the text format had the highest ACC and the image format had the lowest. MathVerse\cite{Zhang_2024_MathVerse} reported that, for mathematical problems containing figures, many multimodal models show higher accuracy when information is given in text than when it is given in figures. Although this study differs in that its subject is not mathematical problems but fill-in-the-blank questions on the Curriculum Guidelines, it showed a tendency similar to that of the prior study.

When using generative AI, students may also input images of textbooks or materials, or PDF files, as they are.
However, the results of this study show that, when the input is not in text format, the degree of match between the output and the Guidelines drops greatly.
Therefore, when students use generative AI to check the vocabulary of the Guidelines, it is desirable to input it in text format.

\subsection{Effect of Attaching the Curriculum Guidelines}

In Experiment 2,
when the PDF of the Curriculum Guidelines was attached to Tests 7 to 11, the ACC of Claude Sonnet 4.6 improved greatly from the text format in Experiment 1 (13.9 to 21.9\%) to 87.7\% or higher.
For Sonnet 4.6, this can be interpreted as the reference material having supplemented the knowledge of the mathematics section that the model lacked.
On the other hand, for GPT-5.3 Instant, the ACC improved in some tests and remained unchanged in others. Gemini 3 Flash did not show a large improvement. This suggests that the way attached knowledge is used differs among LLMs.
Thus, attaching material does not necessarily improve ACC,
and this result agrees with the result of Korver et al. (2026)\cite{Korver_2026_America_Curriculum_guideline} that consistency did not improve consistently even when curriculum standards were given by RAG.
Furthermore, even for Claude Sonnet 4.6 and Claude Opus 4.7, whose ACC improved greatly, incorrect answers such as those shown in Section~\ref{subsec:kekka2} remained.
Therefore, even when reference material is attached, the output of generative AI cannot be trusted as it is.

\subsection{Classification of Incorrect Answers}
\label{subsec:gotou_hallucination_bunrui}

Below, the incorrect answers observed in Experiments 1 and 2 are classified based on the classification of hallucinations\cite{Huang_2024_Survey_on_Hallucination}.

\subsubsection{Factuality hallucination}

The outputs of (A) do not match the original text of the Curriculum Guidelines, as in the example in which [日本国憲法] was answered for [空欄1（正答：教育基本）]. Therefore, (A) corresponds to factuality hallucination.

(A) also included many answers whose meaning is close to the correct answer but that do not match the terms of the Curriculum Guidelines. For example, for [空欄1（正答：数の概念）] of Test 11, the answer [数量] was observed under four conditions in Experiment 1. This type of error remained even in Experiment 2, in which the PDF of the Curriculum Guidelines was attached.

(A) also includes examples in which Hangul was mixed into the answer. For [空欄36（正答：指導の改善）] of Test 3, Gemini 3 Flash replaced the particle 「の」 with the Korean 「\hangulyi{}」 in its answer.

The phenomenon in which an LLM cannot consistently generate text in the language expected by the user has been reported as language confusion\cite{Marchisio_2024_language_confusion}.
That study reports that word-level language confusion in languages with non-Latin scripts occurs mainly with English. In this study, language confusion was observed with Korean rather than English, which differs from the main tendency of the prior study.

Note that outputs containing Hangul can be recognized as errors at a glance, so the risk that students learn them incorrectly is small. Rather, attention is needed when plausible-looking words are output, such as [数量] mentioned below.

Students taking teacher-training courses need to use the words of the Curriculum Guidelines accurately in teacher employment examinations and in the preparation of lesson plans. However, when a plausible-looking word such as [数量] is output, students may learn it without noticing that it differs from the word in the Curriculum Guidelines.

\subsubsection{Faithfulness hallucination (instruction inconsistency)}

The outputs of (B) include the words before and after the blank in the answer. For example, if [教育基本法] is answered for the blank in 「[空欄1]法」, the whole sentence becomes 「教育基本法法」. Likewise, the answer [主体的] for the blank in 「[空欄34]的に」 does not take into account 「的に」, which immediately follows the blank. These outputs do not follow the problem's instruction to answer with the word that fits the blank. Therefore, (B) corresponds to the instruction inconsistency type of faithfulness hallucination.

LLMs generate text based on the occurrence probability of the next token given the preceding context\cite{Inoue_2026_tukuttewakaru}.
Words such as 「教育基本法」 are thought to appear frequently in the training data as fixed expressions forming a single unit.
Therefore, the grouping of words may have been prioritized over the blank format in the output.

For [空欄1（正答：資質）] and [空欄2（正答：能力）] of Test 2, outputs were observed that combined the words of the two blanks into one, [資質・能力].
Because 「資質・能力」 is also an expression in which the two words tend to appear in succession, the grouping of words may have been prioritized, as in (B).
When the words of two blanks are combined in this way, one blank is left over. In (C), the leftover blank was filled with a plausible word that fits the context but does not match the Guidelines, so that the number of blanks matched. In (D), on the other hand, the leftover blank was answered with the word of the following blank, and the subsequent answers were shifted forward one by one. Both (C) and (D) deviate from the instruction to answer for each blank, so they correspond to the instruction inconsistency type.

The outputs of (B) contain the correct word, so students tend to take them as correct. However, they are incorrect as exam answers. Moreover, when the correspondence between blanks and answers is shifted, as in (C) and (D), students who do not notice the shift may incorrectly acquire the words of the subsequent blanks that have been shifted out of place.

\subsubsection{Faithfulness hallucination (logical inconsistency)}

Once the correspondence between blanks and answers is shifted, the shift is usually thought to continue in the subsequent answers. In (E), however, in the middle of the shifted answers, an answer that fits the blank at that position suddenly appeared, and then the output was shifted again. In other words, answers that retained the shift and answers at the correct positions were mixed within the same output, and the output is internally inconsistent. Therefore, (E) corresponds to the logical inconsistency type of faithfulness hallucination.

In an output such as (E), where only some of the answers return to the correct positions, students who check the answers of only some of the blanks may overlook the overall shift.
  
\section{Conclusion}
\label{sec:matome}

In this study, assuming situations in which students in teacher-training courses use generative AI to acquire the vocabulary of the Guidelines, we evaluated, from the users' standpoint, how well the outputs of general-purpose generative AI match the terminology of the Guidelines.
Twelve fill-in-the-blank tests created from the General Provisions and the Commentary (mathematics section) of the Curriculum Guidelines for junior high schools (announced in 2017) were input on the web interfaces of ChatGPT, Claude, and Gemini, and their ACC and the content of incorrect answers were analyzed.
The results for each research question are summarized below.

Regarding how well the outputs of general-purpose generative AI match the terminology of the Guidelines, the ACC in Experiment 1 was only 33.6\% even for the text format, which was the highest.
In particular, the ACC of Tests 7 to 11, created from the Commentary (mathematics section), was 8.1 to 15.4\%, the lowest among all tests.
Therefore, when input to freely available models,
the output does not sufficiently match the terminology of the Guidelines.

Regarding whether the degree of match between the output and the Guidelines changes depending on the input format, ACC was 33.6\% for the text format, 21.2\% for the PDF format, and 6.5\% for the image format, differing greatly by input format.
Therefore, when entering problems into generative AI, it is desirable to use the text format rather than images or PDFs.

Regarding whether the degree of match improves when the Guidelines are attached as reference material, Claude Sonnet 4.6 and Claude Opus 4.7 showed an ACC of 87.7\% or higher on all tests.
On the other hand, the ACC of Gemini 3 Flash remained at 13.9 to 40.8\%, and on some tests it was lower than in Experiment 1.
Therefore, the effect of attaching reference material differs by model.
Moreover, incorrect answers remained even for the models whose ACC improved greatly.

Regarding what types of hallucination are contained in outputs that do not match the terminology of the Guidelines, the incorrect answers were classified into three types of hallucination based on the classification by Huang et al. (2024).

The internal structure and training data of general-purpose generative AI cannot be directly verified.
However, the behavior of the outputs obtained in this study suggests the following about the models' processing.
First, the models do not learn the content of the Guidelines uniformly.
Because the ACC on the Commentary (mathematics section) was lower than on the General Provisions section, the knowledge of the models is thought to be scarce for content for which there are few English translations or few mentions in Japanese documents, such as commentaries for individual subjects.

Second, the models sometimes prioritize groups of words that frequently appear in the training data over the blank format in their output.
The fact that errors of answering fixed expressions as they are, such as [教育基本法] and [資質・能力], were observed is consistent with the fact that LLMs generate text based on the occurrence probability of the next token.

Third, how reference material is used differs by model.
Even when the same Guidelines were attached, there were models whose ACC improved greatly and models whose ACC hardly changed.

The above results
show the following.
First, the outputs of general-purpose generative AI do not necessarily match the terminology of the Guidelines and cannot be trusted as they are.
Second, entering problems in text format and attaching the Guidelines as reference material may reduce errors. However, the effect differs by model, and attaching the material does not eliminate errors.
Third, students need to pay particular attention to words that look plausible but differ from those of the Guidelines, such as [数量], and to shifts in the correspondence between blanks and answers.

At present, when students in teacher-training courses learn the vocabulary of the Guidelines using generative AI, they are required to check the output of the generative AI against the original text of the Guidelines.
 
\section{Future Work}
\label{sec:future}

The following three points can be cited as future work.

First, extension of the experimental conditions.
In this study,
the models were used with minimal prompts, and examining how ACC and the tendency of incorrect answers change when the prompt is varied is future work.

Second, responding to model updates.
Generative AI models are continuously updated, and some of the problems found in this study may have been resolved in newer models.
On the other hand, new types of errors may arise.
Therefore, when models are updated, verification should be repeated using the same tests.

Third, elucidating the causes of errors.
In this study, results thought to originate from the internal processing of the models were obtained, such as errors in which fixed expressions are prioritized over the blank format and the decrease in ACC on the mathematics section.
However, because the internal structure of the general-purpose generative AI used in this study is not disclosed, these causes could not be confirmed.
In the future, we need to verify these hypotheses for models whose internal structure is disclosed, using methods for analyzing internal representations such as that of Schut et al. (2025)\cite{schut_2025_naibuhaeigo}.

Solving these problems and building and developing a system that students in teacher-training courses can use with confidence to learn the vocabulary of the Guidelines is the final challenge for the future.

\end{CJK}
\end{document}

%% file: text/tesuto02_mondaibun.txt
質問 1

次は，中学校学習指導要領の一部である。

適切な語句を記入せよ。

第１節 中学校教育の基本と教育課程の役割

1　各学校においては，[空欄1]法及び[空欄2]法その他の法令並びにこの章以下に示すところに従い，生徒の人間として調和のとれた育成を目指し，生徒の心身の[空欄3]や[空欄4]及び学校や地域の実態を十分考慮して，適切な教育課程を編成するものとし，これらに掲げる目標を達成するよう教育を行うものとする。

2　学校の教育活動を進めるに当たっては，各学校において，第３の１に示す[空欄5]的・[空欄6]的で深い学びの実現に向けた[空欄7]を通して，創意工夫を生かした特色ある教育活動を展開する中で，次の (1) から (3) までに掲げる事項の実現を図り，生徒に[空欄8]を育むことを目指すものとする。

(1) [空欄9]的・[空欄10]的な[空欄11]を確実に習得させ，これらを活用して課題を解決するために必要な[空欄12]力，[空欄13]力，[空欄14]を育むとともに，[空欄15]に取り組む態度を養い，[空欄16]を生かし多様な人々の[空欄17]を促す教育の充実に努めること。その際，生徒の発達の段階を考慮して，生徒の言語活動など，学習の[空欄18]をつくる活動を充実するとともに，[空欄19]を図りながら，[空欄20]が確立するよう配慮すること。

質問 2
３　２の (1) から (3) までに掲げる事項の実現を図り，豊かな創造性を備え持続可能な社会の創り手となることが期待される生徒に，[空欄21]を育むことを目指すに当たっては，学校教育全体並びに各教科，道徳科，総合的な学習の時間及び特別活動（以下「各教科等」という。ただし，第２の３の (2) のア及びウにおいて，特別活動については学級活動（学校給食に係るものを除く。）に限る。）の指導を通してどのような[空欄22]・[空欄23]の育成を目指すのかを[空欄24]にしながら，教育活動の充実を図るものとする。その際，生徒の発達の段階や特性等を踏まえつつ，次に掲げることが偏りなく実現できるようにするものとする。

(1)　[空欄25]が習得されるようにすること。
(2)　[空欄26]力，[空欄27]力，[空欄28]を育成すること。
(3)　[空欄29]に向かう力，[空欄30]を涵養すること。

４　各学校においては，生徒や学校，地域の実態を適切に把握し，教育の[空欄31]の実現に必要な教育の内容等を[空欄32]的な視点で組み立てていくこと，[空欄33]を評価してその[空欄34]こと，教育課程の実施に必要な[空欄35]を確保するとともにその改善を図っていくことなどを通して，[空欄36]こと（以下「カリキュラム・マネジメント」という。）に努めるものとする。